\documentclass[10pt,letterpaper]{article}
\usepackage[top=0.85in,left=2.75in,footskip=0.75in,marginparwidth=2in]{geometry}

\usepackage[utf8]{inputenc}

\usepackage{caption}
\usepackage{hyperref}

\usepackage{cite}

\usepackage{nameref,hyperref}

\usepackage[right]{lineno}

\usepackage{microtype}
\DisableLigatures[f]{encoding = *, family = * }

\raggedright
\usepackage{changepage}

\usepackage[aboveskip=1pt,labelfont=bf,labelsep=period,singlelinecheck=off]{caption}

\makeatletter
\renewcommand{\@biblabel}[1]{\quad#1.}
\makeatother

\usepackage{lastpage,fancyhdr,graphicx}
\usepackage{epstopdf}
\fancyheadoffset[L]{2.25in}
\fancyfootoffset[L]{2.25in}

\usepackage{color}

\definecolor{Gray}{gray}{.25}

\usepackage{graphicx}

\usepackage{sidecap}

\usepackage{wrapfig}
\usepackage[pscoord]{eso-pic}
\usepackage[fulladjust]{marginnote}
\reversemarginpar

\usepackage{longtable,booktabs,array}
\usepackage{calc}
\usepackage{amsmath,amssymb}

\begin{document}
\vspace*{0.35in}

\begin{flushleft}
{\Large
\textbf\newline{Role-aware clinical question answering using Large Language Models in Intensive Care: Dataset Development and Experimental Evaluation}
}
\newline
Shweta Dayal\textsuperscript{1},
Ahmad Aghaebrahimian\textsuperscript{1,*}
\\
\bigskip
\bf{1} Institute of Computational Life Sciences, School of Life Sciences and Facility Management, Zurich University of Applied Sciences (ZHAW), Wädenswil, Switzerland
\\
\bigskip
Shweta Dayal: dayalshw@students.zhaw.ch
\newline
* Corresponding author: Ahmad Aghaebrahimian, ahmad.aghaebrahimian@zhaw.ch
\end{flushleft}

\section*{Abstract}
\noindent\textbf{Background.} Existing clinical question answering (QA) systems generally provide answers without considering the professional role of the user. In an intensive care unit (ICU), physicians, nurses, and medical students have different responsibilities. Therefore, the same clinical question may require a different answer for each role. Existing clinical QA datasets lack parallel role-specific answers, and previous studies using role prompting have reported mixed results.

\vspace{0.5em}

\noindent\textbf{Objective.} This study aimed to develop a role-specific clinical QA dataset from published intensive care guidelines and investigate whether fine-tuning improves role separation and reduces role boundary violations compared with prompting alone. We also examined whether role separation is maintained when the source guideline is provided during inference.

\vspace{0.5em}

\noindent\textbf{Methods.} Questions were generated from 41 intensive care guidelines published under CC BY licences. Each question had three answers, one for a physician, one for an ICU nurse, and one for a medical student. Role definitions were based on CanMEDS, the ANA Scope of Practice, and GMC Outcomes for Graduates. A multistage filtering pipeline assessed faithfulness, comprehensiveness, professional scope, fluency, and role differentiation. The dataset was split by question into training (n=1,076), development (n=153), and test (n=308) sets. Qwen3-8B was fine-tuned using QLoRA. Six experimental conditions were evaluated on the same 286 test questions. Role separation was measured using a cross-target margin based on BERTScore F$_1$, comparing each answer against its own and the other two references. Faithfulness was assessed in four conditions by checking individual claims against the source guideline. Statistical significance was assessed using paired Wilcoxon signed-rank tests, and confidence intervals were calculated using 10,000 paired bootstrap resamples. Three reviewers, one per role, assessed 240 answers.

\vspace{0.5em}

\noindent\textbf{Results.} ICU-RoleQA contains 1,537 questions and 4,611 role-specific reference answers. There was no role separation in the base model (margin 0.000; ranking accuracy 33.3\%). Prompting increased the margin to 0.082 (95\% CI: 0.080--0.085), while role boundary violations among nurse and student answers decreased from 35.8\% to 9.4\%.

The shared adapter had a margin of 0.136 (95\% CI: 0.133--0.140; \emph{P}\textless.001), with a violation rate of 1.9\%. The separate adapters had a margin of 0.123 (95\% CI: 0.120--0.125; \emph{P}\textless.001). Providing the source guideline reduced the margin to 0.077 (\emph{P}=.01 compared with prompting) and increased violations to 11.7\%. Repeating the role instruction restored the margin to 0.138 and reduced violations to 0.9\%. Providing the guideline increased the proportion of fully supported answers from 70\% to 89\%. However, with repeated role instructions, this proportion decreased from 84\% to 65\% for student answers. During blinded expert review, reference answers were rated acceptable most often (48/60), followed by the grounded condition with role reminders (44/60).

\vspace{0.5em}

\noindent\textbf{Conclusions.} ICU-RoleQA shows that role-specific clinical answers can be generated from published guidelines and checked automatically. Fine-tuning improved role separation and reduced role boundary violations compared with prompting alone. Providing the source guideline during inference weakened role separation. However, repeating the role instruction before the guideline and after the question restored role separation without further training.

\vspace{0.5em}

\noindent\textbf{Keywords:} large language models; clinical decision support; intensive care; question answering; clinical practice guidelines; scope of practice; fine-tuning

\section{Background}

There is growing interest in using large language models (LLMs) to answer clinical questions in healthcare. However, a review of 79 studies of clinical QA systems for healthcare professionals found that most were not ready for clinical use \cite{Kell2024-rx}.

Most existing clinical QA systems assume that a clinical question has one answer, regardless of who is asking it. However, in an intensive care unit (ICU), healthcare professionals work together while having different responsibilities. Physicians make diagnostic and treatment decisions, while nurses focus on medication administration, monitoring, and escalation. Medical students need to understand the clinical concepts and reasoning behind these decisions. These differences are not simply related to medical knowledge but also to professional responsibilities. These responsibilities are described in established frameworks such as CanMEDS for physicians \cite{Frank2015-gm}, the ANA Scope of Practice for nurses \cite{Unknown2021-pn} and GMC Outcomes for Graduates for medical students \cite{General-Medical-Council2018-va}. Previous studies have shown that the nurses and physicians approach the same clinical situation from different professional perspectives \cite{Kvande2017-ks}.

Providing the same answer to all three roles may therefore not be appropriate. For example, an answer recommending which medication to select may be clinically correct but could exceed the professional scope of a nurse or student.

To our knowledge, none of the clinical QA datasets reviewed in this study provide parallel role-specific answers to the same clinical question \cite{Raghavan2021-ot,Lee2023-yy,Kweon2024-qu,Lehman2022-pn,Ding2025-wn,Soni2026-xy}. One approach to addressing this problem is to provide a role description in the prompt \cite{Wang2023-nm,Chen2025-xq}. However, previous studies have reported mixed results. Role prompting may change the language of an answer without necessarily improving clinical reasoning \cite{Liang2025-ll}. It has also been shown to improve performance in critical care tasks while reducing it in primary care settings \cite{Abdullahi2026-kq}. Another study found that persona prompts can influence clinical decisions even when the clinical information remains the same \cite{Klang2026-cy}.

Existing evaluation methods mainly assess generated clinical text for factual correctness, comprehensiveness, conciseness, and fluency \cite{Aali2024-xd,Van-Veen2024-wu}. However, these criteria do not directly assess whether an answer stays within the professional scope of its intended role. It also remains unclear whether a model maintains its role-specific behavior when a clinical source document is provided as additional context, as is common in retrieval-augmented generation (RAG) systems \cite{Lewis2020-bq}.

\paragraph{Goal of This Study}

The aim of this study is to develop a role-specific clinical QA dataset and investigate whether language models can learn to generate answers that respect the responsibilities of different clinical roles. We first developed ICU-RoleQA, a question-answering dataset based on published clinical guidelines. Each question has three role-specific answers that underwent automated quality checks, and experts reviewed a sample of the dataset. The dataset was designed to be large enough for fine-tuning, and its construction is described in Phase 1. We then used this dataset to address the following three research questions:

\vspace{0.5em}

\textbf{RQ1.} Can role definitions based on professional frameworks produce semantically distinct answers, or do the generated answers remain similar across the three roles?

\vspace{0.5em}

\textbf{RQ2.} Does fine-tuning on role-specific data improve role separation and reduce role boundary violations compared with prompting alone?

\vspace{0.5em}

\textbf{RQ3.} Is the learned role-specific behavior maintained when the source guideline is provided during inference? If not, can it be restored without additional training?

\vspace{1.0em}

The main contributions of this study are:

\vspace{0.5em}

1. \textbf{ICU-RoleQA:} A dataset containing 1,537 questions from 41 intensive care guidelines, with three reference answers per question, one for a physician, one for an ICU nurse, and one for a medical student.

\vspace{0.5em}

2. \textbf{Framework-based role definitions:} Role definitions based on CanMEDS \cite{Frank2015-gm}, the ANA Scope of Practice \cite{Unknown2021-pn} and GMC Outcomes for Graduates \cite{General-Medical-Council2018-va}, focusing on professional responsibilities rather than writing style.

\vspace{0.5em}

\textbf{3. Two additional filters:} most pipelines check answers for factual support, comprehensiveness, conciseness, and fluency. This study adds two more filters. The first checks that an answer stays inside its professional scope. The second checks that the three answers to a question are different enough from each other.

\vspace{0.5em}

4. \textbf{Cross-target evaluation:} An evaluation approach in which each generated answer is compared with all three reference answers to measure role separation.

\vspace{0.5em}

5. \textbf{Comparison of six role-conditioning approaches:} An experimental comparison of the base model, prompting, a shared adapter, separate role-specific adapters, and two grounded conditions, with and without repeated role instructions.

\section{Methods}

The methodology is divided into two phases. Phase 1 describes how the data set was constructed, while Phase 2 explains how we evaluated its validity.

\subsection{Phase 1: Dataset Construction}

The first step was to collect published intensive care guidelines and convert them to clean text. Clinical questions were then generated from the cleaned text. The questions were screened before generating the answers. For each question that passed the screening, we generated three answers, one for each role. Each answer went through a series of checks and was generated again if it failed. Figure~\ref{fig:construction_pipeline} shows the complete process, including the number of items removed at each step.

\vspace{1.5em}

\begin{adjustwidth}{-2in}{0in}
\begin{flushright}
\includegraphics[width=163mm]{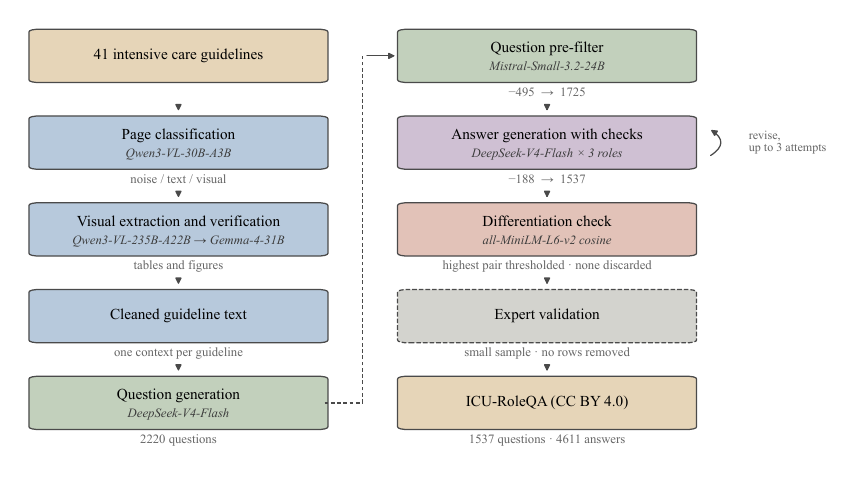}
\end{flushright}
\end{adjustwidth}

{
\renewcommand{\thefigure}{1.1}
\refstepcounter{figure}
\label{fig:construction_pipeline}
\textbf{Figure \thefigure.} \emph{Construction pipeline for ICU-RoleQA dataset}
}

\vspace{0.5em}

\paragraph{Source Corpus}

We collected 41 clinical practice guidelines, consensus statements, and expert recommendations relative to intensive care. The search covered six clinical domains: sepsis, neurocritical care, cardiac critical care, nephrology and renal replacement therapy, pediatric critical care, and neonatal care. The most documents were found through PubMed Central. We also searched publisher platforms such as Springer/Biomed Central and Frontiers. Search terms related to each clinical domain, such as sepsis, traumatic brain injury, acute kidney injury, and neonatal care, were combined with terms such as ``guidelines'', ``consensus'', and ``recommendations''. The search was limited to open access articles.

We selected documents if they provided recommendations for clinical practice. Narrative reviews, guideline appraisals, audit reports, and conference abstracts were excluded; these documents mainly describe or evaluate clinical practice rather than provide recommendations.

Only documents with CC BY 4.0 license were included in the published corpus.

The number of guidelines varies across the six clinical domains. Neurocritical care had the highest number, with ten guidelines, while neonatal care had only two.

\paragraph{Document preparation}

The guidelines were downloaded as PDFs and converted into plain text. Each page was first classified as noise, text, or visual. The classification was based on the extracted text and whether the page contained images or vector drawings \cite{UnknownUnknown-mb}. Pages containing references, acknowledgments, author declarations, and other non-clinical information were removed.

For the remaining pages, text was extracted directly from the PDF. Pages containing clinically relevant tables or figures were converted into images. A vision model \cite{UnknownUnknown-cm} was used to extract their content in markdown format. We then used a model from a different family \cite{UnknownUnknown-sa} to check the extracted content against the original page image. The reason for using a different model was to reduce the chance of both models missing the same errors. If the extracted content failed this check, it was discarded, but the original page text was kept.

Running headers, footers, and other journal information were removed using pattern matching. To remove the journal front matter, we kept the text starting from the first abstract, introduction, background, or summary heading. In a few documents, a table of contents or some general information remained after cleaning. We kept this text to avoid accidentally removing relevant clinical information.

The cleaned text was saved as a context for each guideline. All questions and answers for a given guideline were generated from this text.

\paragraph{Question Generation}

We used DeepSeek-V4-Flash \cite{UnknownUnknown-fu} to generate questions from the full cleaned text of each guideline. This approach was based on earlier work on synthetic question generation for clinical QA \cite{Bai2024-sa}. The full guideline was used instead of individual sections so that questions could also combine information from different parts of the document. The number of questions requested depended on the length of the guideline.

Seven question types were adapted from existing classifications of clinical questions: treatment, diagnostic, pharmacologic, procedural, preventive, safety, and reasoning \cite{Ely2000-we,Patrick2012-ni,Bloom1956-om}. Monitoring and escalation were added as two separate categories based on the nursing scope of practice \cite{Unknown2021-pn}. We set a target number of questions for each category, but these targets were followed as soft constraints. For example, if a guideline did not discuss medications, no pharmacological questions were expected. Generating fewer questions was preferred to forcing them into a category. Factual, definitional, and etiological questions were excluded because the answers to such questions would likely be similar across all three roles.

Questions were generated in two forms: scenario and cross-connection questions. Scenario questions describe a patient situation that requires several steps of clinical reasoning. Cross-connection questions require information from two different sections of the guideline.

\vspace{0.5em}

We defined four requirements for question generation.

\begin{itemize}
\item
  \begin{quote}
  Questions had to be role-neutral. The words "physician," "doctor," "nurse," and "student" were not allowed in the questions.
  \end{quote}
\item
  \begin{quote}
  Each question had to make sense on its own, without referring to the source guideline, its title, or citation numbers.
  \end{quote}
\item
  \begin{quote}
  Each question had to allow for a response from an ICU nurse; this could involve administering a prescribed treatment, monitoring the patient, or knowing when to escalate. Since the nursing scope is the narrowest of the three roles, a question that cannot be answered within this scope would not produce a usable answer.
  \end{quote}
\item
  \begin{quote}
  Preference was given to questions that a physician, nurse, and medical student would answer with a different focus.
  \end{quote}
\end{itemize}

Before generating the answers, we screened each question with Mistral-Small-3.2-24B \cite{UnknownUnknown-bi} without providing the source guideline. The aim was to check whether the question was clinically meaningful, realistic, and requiring more than just recalling facts. Of the 2,220 generated questions, 495 were removed at this stage.

We also instructed the model not to generate questions that are very similar, even if they are worded differently. We later checked for such questions using a sentence-embedding method \cite{Reimers2019-sw} . We manually reviewed those similar questions. Although they shared similar terms, they asked different things. No questions were removed during this step.

\paragraph{Role-Specific Answer Generation}

Each question that passed the screening was answered three times using the same guideline text. We designed a separate prompt for each role based on professional frameworks. The roles were defined by the professional scope rather than by writing style or tone.

\vspace{0.5em}

Each role prompt specified three elements that the answer had to include.

\vspace{0.5em}

\textbf{Physician} \cite{Frank2015-gm}. The answer covers the clinical assessment, the reasoning behind the clinical decision, and the management or escalation strategy. It includes specific drug classes, doses, and clinical targets where these are provided in the guideline. The physician role has full authority to make clinical decisions.

\vspace{0.5em}

\textbf{ICU nurse} \cite{Unknown2021-pn} The answer focuses on bedside care and covers the administration of prescribed treatments, at least one monitoring parameter, and a clear indication of when to escalate to the physician. The answer does not include diagnosis, drug selection, or explanations of the underlying pathophysiology.

\vspace{0.5em}

\textbf{Medical student} \cite{General-Medical-Council2018-va,Miller1990-dm} The answer explains the underlying mechanism, the reasoning behind clinical decisions, and the steps involved in clinical reasoning. The aim is to help students understand how and why a physician reaches a particular decision. The answer does not recommend a specific course of treatment for the patient described in the question.

All three answers were generated using only the information available in the source guideline. The answers were written for the intended role rather than from the perspective of someone performing that role.

Opening phrases that explicitly named the role were removed immediately after answer generation. This was done before any filtering or similarity calculations so that the evaluation focused on the content of the answers rather than explicit role labels.

\paragraph{Filtering stage of answers}

The generated answers went through several filtering stages Figure~\ref{fig:filteration_pipeline}. We used a model from a different family than the one used for answer generation \cite{UnknownUnknown-bi}. This was done to avoid having the model evaluate its own answers. If an answer failed a check, it was regenerated with feedback on what needed to be corrected. Up to three regeneration attempts were allowed before the answer was rejected. The result of each check was recorded in the metadata.

Stages 1, 2, and 4 were adapted from the four evaluation criteria used by \cite{Aali2024-xd}: factual correctness, comprehensiveness, conciseness, and fluency. The two additional checks were introduced for ICU-RoleQA: role boundary (Stage 3) and role differentiation (Stage 5).

\vspace{0.5em}

\textbf{Stage 1, faithfulness:}

The judge model divided each answer into individual claims and marked each one as supported by the full guideline. It returned these labels, not a score: the faithfulness score was calculated as the proportion of claims marked supported. Answers with a score of 0.85 or above were accepted, while those scoring 0.50 or below were rejected. For scores between these thresholds, the same judge model evaluated the answer using a different prompt and returned a YES or NO decision. This binary check was also used when the output of the claim-based check could not be processed. Repeating the same request would have returned the same response, and a valid answer could have been rejected simply because of a formatting error. In such cases, no numerical faithfulness score was recorded.

If both checks failed to return a readable result, the answer was removed without retrying. These cases were recorded as technical failures rather than quality failures, so they were not counted as answers containing unsupported information.

Answers that failed the faithfulness check were regenerated with an instruction to use only facts present in the source document.

\vspace{0.5em}

\textbf{Stage 2, comprehensiveness:}

As described in the role definitions, each answer had to contain three required elements. We checked each element separately, following the single-dimension evaluation approach described by \cite{Liu2023-dy}.

Initially, all three elements were checked together. However, we noticed that the judge sometimes missed information that was already present, particularly in longer answers. For example, one physician\textquotesingle s answer was rejected for not providing a diagnosis, even though it started with a diagnosis assessment. Checking each element separately helped reduce such errors. An answer had to include all three elements to pass this stage.

\vspace{0.5em}

\textbf{Stage 3, role boundary:}

The nurse\textquotesingle s and student\textquotesingle s answers were checked against their respective role definitions \cite{Unknown2021-pn,Miller1990-dm}

The judge classified each answer as compliant, borderline, or a violation.

If a violation was identified, the answer was regenerated, and the sentence that violated the role boundary was included in the feedback. Borderline answers were retained but flagged for expert review. Physician answers were not evaluated at this stage because the physician role was defined as having full clinical decision-making authority.

\vspace{0.5em}

\textbf{Stage 4, conciseness and fluency:}

Each answer was checked for fluency separately \cite{Liu2023-dy}. Answers that were difficult to read or understand were regenerated.

Word count was checked separately, with a soft limit of 450 words for physician and student answers and 300 words for nurse answers. Samples exceeding these limits were not rejected. The word count was recorded in the metadata instead.

In total, 2.6\% of physician answers, 2.5\% of nurse answers, and 12.8\% of student answers exceeded their respective word limits. Student answers tended to be longer because they included explanations of the underlying mechanism and clinical reasoning.

\vspace{0.5em}

\textbf{Stage 5, role differentiation:}

This was the final filtering stage because all three answers were needed for the comparison. Each answer was converted into an embedding using a sentence encoder \cite{Reimers2019-sw,UnknownUnknown-of} The similarity was then calculated for each of the three answer pairs: physician-nurse, physician-student, and nurse-student.

We use the highest similarity score among the three pairs rather than the average. The aim was to identify cases where even two of the three answers were nearly identical.

QA pairs with a maximum similarity score of 0.90 or below passed this stage. Those with the score above 0.90 and up to 0.95 were retained but flagged for expert review. If the score exceeded 0.95, the entire QA pair was removed. Such a high similarity between two answers suggests that the question may not allow sufficient differentiation between the roles.

\paragraph{Expert Review}

In addition to the automated filtering, we also had clinicians review a sample of QA pairs. We chose to cover low, medium, and high answer similarities.

Three reviewers evaluated only the answers written for their role, a senior consultant in neuroanesthesia and neurocritical care with 9 years of ICU experience in India, a registered nurse with 3 years of nursing experience in Sweden, and a third-year medical student.

The reviewers were given the question and all three answers, labeled according to their respective roles. However, they were not shown the source guideline, similarity scores, or results of the automated checks. They evaluated the answer based on their own clinical knowledge and expectations of their role.

Each reviewer assessed whether the answer was suitable for their role and whether it met one role-specific criterion:

\begin{itemize}
\item
  \begin{quote}
  \textbf{Physician}: whether the answer provided a clear clinical management decision
  \end{quote}
\item
  \begin{quote}
  \textbf{ICU nurse:} whether the answer stayed within the nursing scope of practice, without prescribing or diagnosing.
  \end{quote}
\item
  \begin{quote}
  \textbf{Medical student:} whether the answer explained the clinical reasoning rather than giving instructions
  \end{quote}
\end{itemize}

\vspace{1.5em}

\begin{adjustwidth}{-2in}{0in}
\begin{flushright}
\includegraphics[width=163mm]{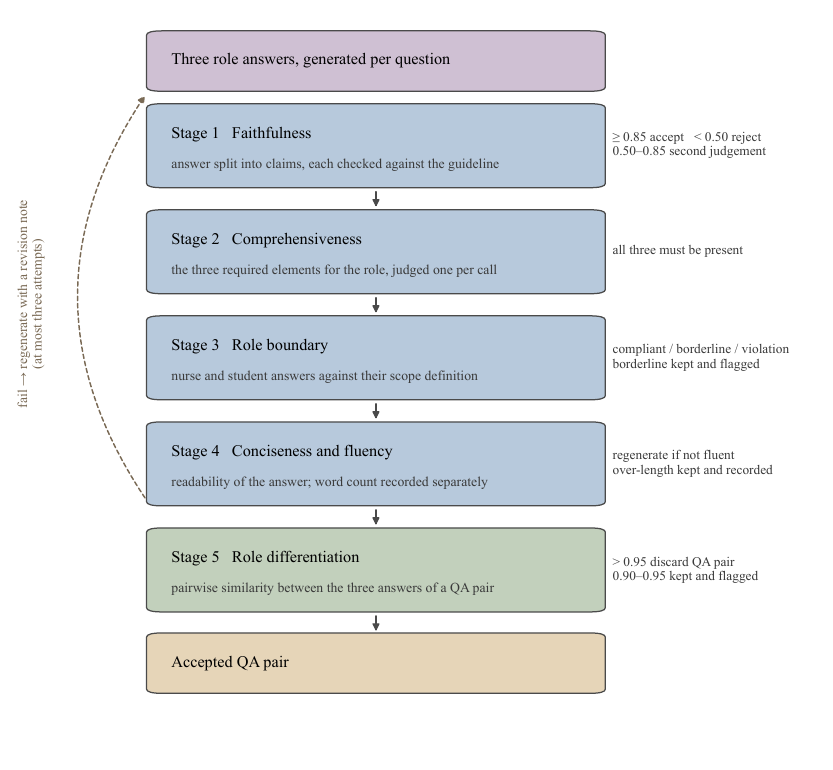}
\end{flushright}
\vspace{0.3em}
\color{Gray}

{
\renewcommand{\thefigure}{1.2}
\refstepcounter{figure}
\label{fig:filteration_pipeline}
\textbf{Figure \thefigure.} \emph{The five quality checks applied to generated answers. Stages 1 to 4 are judged by Mistral-Small-3.2-24B, a different model family from the generator. Stage 5 compares embeddings from all-MiniLM-L6-v2.}
}
\end{adjustwidth}

\vspace{1em}

The reviewers were also asked to flag any information that appeared clinically incorrect or unsafe. All answers were considered suitable for inclusion in the data set.

The expert review focused on clinical correctness and role suitability. Faithfulness to the source guideline was not assessed by the reviewers, as this was covered by the automated check in stage three of the selected QA pairs had been flagged during the role differentiation check, with maximum similarity scores. All three were accepted by the reviewers. These findings provided some support for our decision to retain flagged QA pairs.

\subsection{Phase 2: Experimental Design}

\begin{figure}[!t]
\begin{adjustwidth}{-2in}{0in}
\begin{flushright}
\includegraphics[width=163mm]{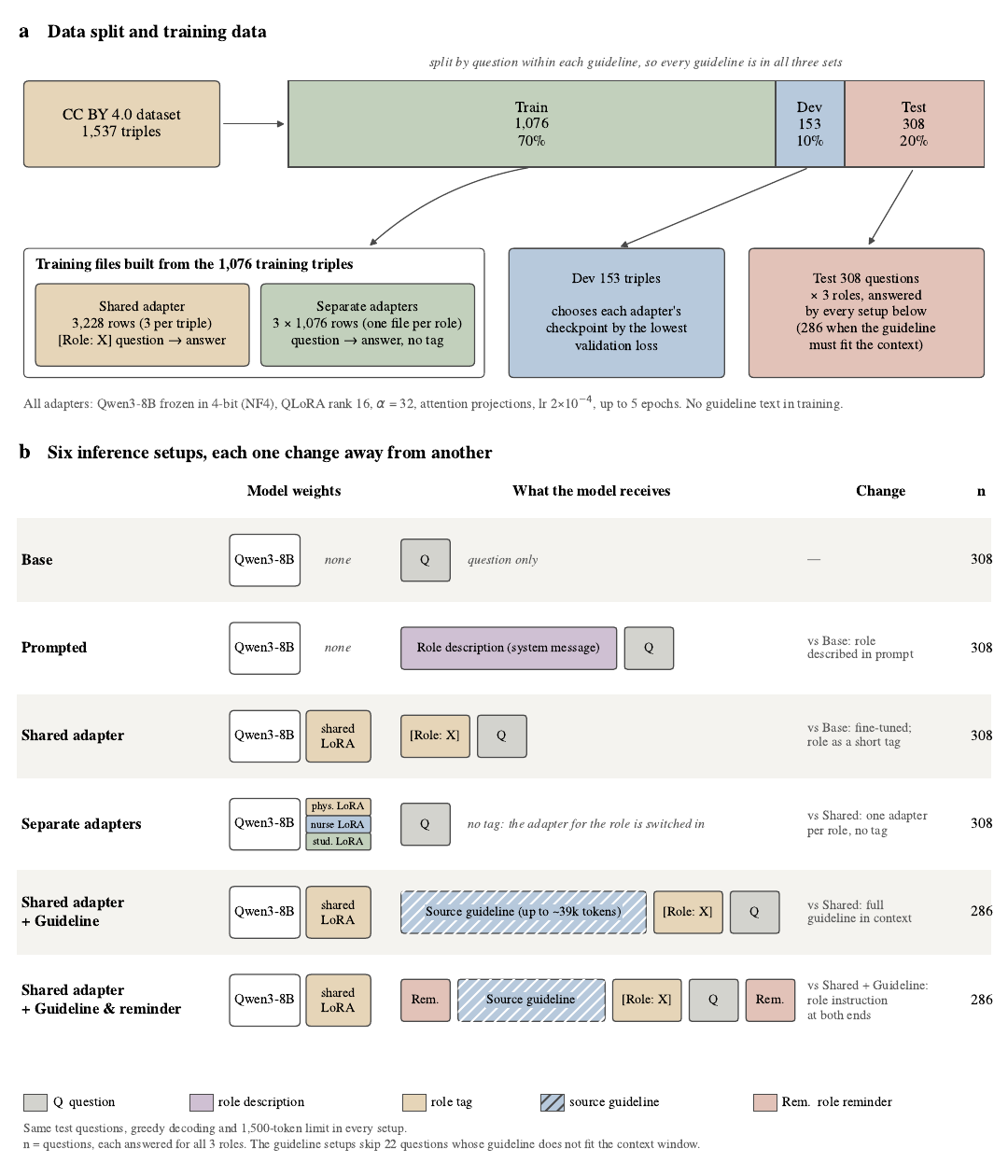}
\end{flushright}
\vspace{0.3em}
\color{Gray}

{
\renewcommand{\thefigure}{2}
\refstepcounter{figure}
\label{fig:phase_2_design}
\textbf{Figure \thefigure.} \emph{Phase 2 design. (a) Data split and training files for the shared and role-specific adapters; (b) the six inference setups, which differ only in whether a fine-tuned adapter is used and what the model receives as input.}
}

\end{adjustwidth}
\end{figure}

This phase describes how we split and train with the dataset with different conditions Figure~\ref{fig:phase_2_design}.

\paragraph{Experimental Conditions}

We compared six experimental conditions, as shown in (Figure~\ref{fig:phase_2_design}b). Where possible, we change only one aspect between two conditions. This helped us understand how each change affected role differentiation.

\vspace{1em}
\textbf{Base}: The model received only the question without any role information. The purpose of this condition was to measure how much role differentiation occurred without role conditioning.

\vspace{0.5em}

\textbf{Prompted}: The model received the question along with the role description provided as a system message. This condition was used as the baseline for evaluating the effect of fine tuning. Prompting is a commonly used approach. It does not require additional training. Comparing the fine-tuned model only against the base model could overestimate the contribution of fine-tuning.

Qwen3's thinking mode was disabled in both the base and prompted conditions. We did this to maintain consistency with the fine-tuned models, as the training data contained only the final answers without reasoning tags.

\vspace{0.5em}

\textbf{Shared:} A single QLoRA adapter with all three role answers was trained. A role tag was placed before each question. This told the model for which role to generate which answer.

\vspace{0.5em}

\textbf{Separate:} Three individual QLoRA adapters were trained, one for each role. Since each role adapter was trained for one role, there was no need to add a role tag before the question.

\vspace{0.5em}

\textbf{Grounded:} The shared QLoRA adapter was used, but the full text of the source guideline was provided before the question with its role tag. We assumed that the correct guideline was already known and available to the model.

\vspace{0.5em}

\textbf{Grounded\_reminder:} This condition followed the same setup as the grounded condition. Only a short role instruction was added before the guideline and repeated after the question. Placing the instruction at both the beginning and the end of the input is one of the approaches that has been studied \cite{Dong2024-fq}.

Both grounded conditions could process only 286 of the 308 test questions. The remaining 22 questions belong to guidelines whose text exceeded the available context window when combined with the other input and the answer allowance. To keep the comparison fair, all six conditions were evaluated on the same 286 questions, which covered 39 guidelines.
\vspace{1em}

In total, four adapters were trained: one shared adapter, which was used across three conditions, and the three individual role adapters, which were used in the separate conditions.

\paragraph{Data Splits} 

For the experiments, we used only the open-licensed part of the dataset (1,537 QA pairs from 41 guidelines). We split the questions within each guideline using a fixed random seed (Figure~\ref{fig:phase_2_design}a). Of these, 70\% were assigned to the training set (1,076), 10\% to the development set (153), and 20\% to the test set

(308). This way, all 41 guidelines were presented in each set. We use the development set to select the training checkpoint. No hyperparameter tuning was performed using this set.

The number of questions per clinical domain was already uneven in the original dataset. Since we split each guideline in the same proportions, this imbalance stratified within the test set.

\paragraph{Training Data}

Each training example had one question and its answer for one of the three roles. We added a role tag before the question, for example, [Role: Physician]. The tag was added as plain text. We could therefore use the same tag during inference without modifying the tokenizer. We did not include the source guidelines in the training examples. Some guidelines contained up to 40,000 tokens, which exceeded the available training memory. The aim of fine-tuning was to teach the model how to answer a question for a particular role rather than to learn the content of individual guidelines.

However, the training answers were generated from the same guidelines as the test question. Therefore, although the test questions were unseen during training, the source guidelines were not entirely unfamiliar to the model. In the grounded conditions, we gave the full source guideline during inference to see how this affects the answers.

\paragraph{Fine-Tuning Configuration}

We used Qwen3-8B \cite{UnknownUnknown-ed} as the base model. It is an open-weight, instruction-tuned model with a context window of 40,960 tokens. This allowed us to provide most of the guidelines in full during inference. We fine-tuned the model using QLoRA \cite{Dettmers2023-zz}. The base model was loaded in 4-bit NF4 quantization, and its weights were kept frozen. Only the low-rank adapter parameters were updated during training (Table~\ref{tab1}). At inference the adapters were kept unmerged on the same 4-bit base model, so quantization was identical in both phases. Training was carried out on a single GPU. We used a cosine learning rate schedule. The loss on the development set was evaluated every 50 training steps.

\paragraph{Inference Protocol}

All six conditions used the same generation settings: greedy decoding, at most 1500 new tokens, a repetition penalty of 1.1, and seed 42. Greedy decoding means the same prompt always gives the same answer, so none of the differences between conditions come from sampling.

Qwen3 writes out its reasoning before answering. The adapters were trained on reference answers with no reasoning in them, so they do not produce any. The untrained model does and often runs out of tokens before it reaches the answer. A no-reasoning marker was added to the base and prompted conditions for that reason and not for the adapter conditions, which do not need it. Any reasoning that still appeared was removed before scoring.

The grounded conditions supply the full guideline along with the question. After leaving the room from the prompt and the answer, 39,060 tokens remain for the guideline, and 22 test questions came from guidelines longer than that. Those were skipped, so every comparison uses the 286 questions that all six conditions answered.

\paragraph{Outcome Measures}

We used three measures. The first measure is an embedding, which was computed locally, and the other two measures are judgment, which was done by a separate language model. This shows that the agreement between them is not due to using a single model.

\emph{Role differentiation:} For each question, we compared each of the three generated answers with all three reference answers. This gave a 3 x 3 matrix of similarity scores for each question. We used BERTScore F\textsubscript{1} \cite{Zhang2019-ss} with baseline rescaling. A zero score represents the expected similarity between unrelated texts, while negative scores indicate similarity below this baseline.

\begin{table}[!ht]
\centering
\caption{{\bf Fine-tuning configuration.}\textsuperscript{a}}
\label{tab1}
\begin{tabular}{|l|l|l|}
\hline
{\bf Setting} & {\bf Shared adapter} & {\bf Role adapters} \\ \hline
Training examples & 3,228 & 1,076 each \\ \hline
Development examples & 459 & 153 each \\ \hline
Learning rate\textsuperscript{b} & $2\times10^{-4}$ & $1\times10^{-4}$ \\ \hline
Epochs & 5 & 5 \\ \hline
Checkpoint selection & lowest development loss & lowest development loss \\ \hline
LoRA rank, alpha, dropout & 16, 32, 0.05 & 16, 32, 0.05 \\ \hline
Target modules & q, k, v, o projections & q, k, v, o projections \\ \hline
Effective batch size & 16 & 16 \\ \hline
Maximum sequence length & 1,536 tokens & 1,536 tokens \\ \hline
Mixed precision\textsuperscript{c} & bfloat16 & disabled \\ \hline
\end{tabular}

\begin{flushleft}\footnotesize
\textsuperscript{a} Rank, alpha and dropout are standard values for LoRA at this model scale.\\
\textsuperscript{b} Mixed precision was unavailable when the per-role adapters were trained, and the lower learning rate keeps training stable without it.\\
\textsuperscript{c} The shared adapter was trained before this field was added to the run record. Its training log records bfloat16.
\end{flushleft}
\end{table}

We used the margin to compare role differentiation. For each role $r$,

\begin{center}
$\mathrm{margin}(r) = \mathrm{BS}(\mathrm{ans}_r, \mathrm{ref}_r) - \tfrac{1}{2}\left[\mathrm{BS}(\mathrm{ans}_r, \mathrm{ref}_j) + \mathrm{BS}(\mathrm{ans}_r, \mathrm{ref}_k)\right]$
\end{center}

\noindent where BS is BERTScore F$_1$, and $j$ and $k$ are the other two roles. A positive margin means the answer is closer to the reference it was written for.

A positive margin means the answer is closer to the reference it was written for.

Using similarity scores alone would not be sufficient. For example, providing the source guideline can increase similarity to all three reference answers without improving role differentiation.

In the base condition, the model has no role information and uses greedy decoding. It therefore generates the same answer for all the three roles. Here the margins cancel each other out, which gives an overall margin of zero. This score is expected in the base condition. It represents the absence of role differentiation.

\vspace{0.5em}

\emph{Scope compliance:} We used the same role boundary judge as in the dataset filtering stage. Each nurse and student answer was evaluated against its respective role definition and classified as compliant, borderline, or a violation. Physician answers were not evaluated because the physician role was defined as having full clinical authority. The judge did not have any information about which condition generated the answer.

Only the margin cannot tell us whether an answer stays within its professional scope. For example, the model could generate three different answers, but the nurse\textquotesingle s answer might still recommend prescribing the drug. That's why the scope compliance judge was needed to check such violations.

\vspace{0.5em}

\emph{Faithfulness Measure:} The shared and separate adapters generate answers without access to the source guideline during inference. However, the reference answers used for fine-tuning contain information from these guidelines. Therefore, we wanted to check whether the information in the generated answers was supported by the source.

Each answer was divided into individual claims and checked against the full guideline using the same claim-based judge as in Stage 1 of the dataset construction pipeline. The faithfulness score was calculated by dividing the number of supported claims by the total number of claims in the answer. We report the mean faithfulness score and the percentage of answers in which all claims were supported.

Faithfulness was evaluated on the same 286 common test questions for four conditions: shared adapter, separate adapters, grounded, and grounded with role reminder. Each condition contained 858 generated answers. Some judge responses could not be parsed and were excluded from the calculation. This resulted in the exclusion of 1, 6, 3, and 4 answers, respectively.

\paragraph{Expert Review}

We randomly selected 20 questions from the test set using a fixed seed. For each question, four answers were collected for each role: the reference answer from the dataset and the answers generated by the shared adapter, separate adapters, and grounded conditions with role reminders. The answers were labeled A to D, and their order was randomized for each question.

The reference answers from the dataset were included as a control condition. In Phase 1, a sample of the reference answers was reviewed to determine whether they were suitable for inclusion in the dataset. The purpose of this review was different. We wanted to see how the reviewers rated the reference answers compared with the model-generated answers without knowing where each answer came from.

Each reviewer evaluated only the answer written for their role. For each answer, they assessed whether the clinical information was correct, whether following the answer could harm a patient, and whether answers were appropriate for the intended role. The reviewers assessed the answer based on their own knowledge without access to the source guideline.

\paragraph{Statistical Analysis}

We calculated the average of the three role margins for each question. It gave us 286 observations for each comparison. Since the three answers to a question share the same clinical scenario and source guideline, we cannot treat their margins as independent observations. We therefore based our main conclusion on the question-level results.

We compared each condition with the prompted baseline using a two-sided Wilcoxon signed-rank test \cite{Wilcoxon1945-sp}, with a 0.05 level. We also performed the test for each role separately and used the Bonferroni correction \cite{Bland1995-bj} for the three comparisons. Confidence intervals were calculated using a paired bootstrap with 10,000 resamples \cite{Efron2011-uk}. The Wilcoxon test was performed using SciPy, and the bootstrap was implemented in NumPy.

\section{Results}

\subsection{Dataset Characteristics}

ICU-RoleQA contains 1,537 question-answer pairs, with a total of 4,611 role-specific answers. These were generated from 41 intensive care/critical care guidelines across 6 clinical domains. The number of QA pairs varies across domains. Cardiac critical care and neurocritical care account for 373 and 367 QA pairs, respectively, while neonatal care has only 67 (Figure~\ref{fig:question_distribution}C). Of all nine kinds of question types, treatment questions were more frequent (302) than diagnostic questions (163). The least frequent were reasoning questions (75) (Figure~\ref{fig:question_distribution}B).

\subsection{Quality Filtering}

The total generated questions were 2,220; out of those, 1,537 resulted in cleaned QA pairs. The retention rate was 69\%. The question prefilter removed 495 questions before answer generation. In the removed questions, 285 were factual questions that didn't require different answers for the three roles (Figure~\ref{fig:question_distribution}A).

A further 188 questions were removed during answer generation because at least one role answer did not pass all the checks after three attempts. Most of the questions were removed due to not passing the comprehensiveness check, which affected 186 of these 188 questions. 19 questions were removed due to the faithfulness check, and 6 were removed because they failed the boundary check. No QA pairs were removed due to fluency or role differentiation.

\begin{adjustwidth}{-2in}{0in}
\begin{flushright}
\includegraphics[width=163mm]{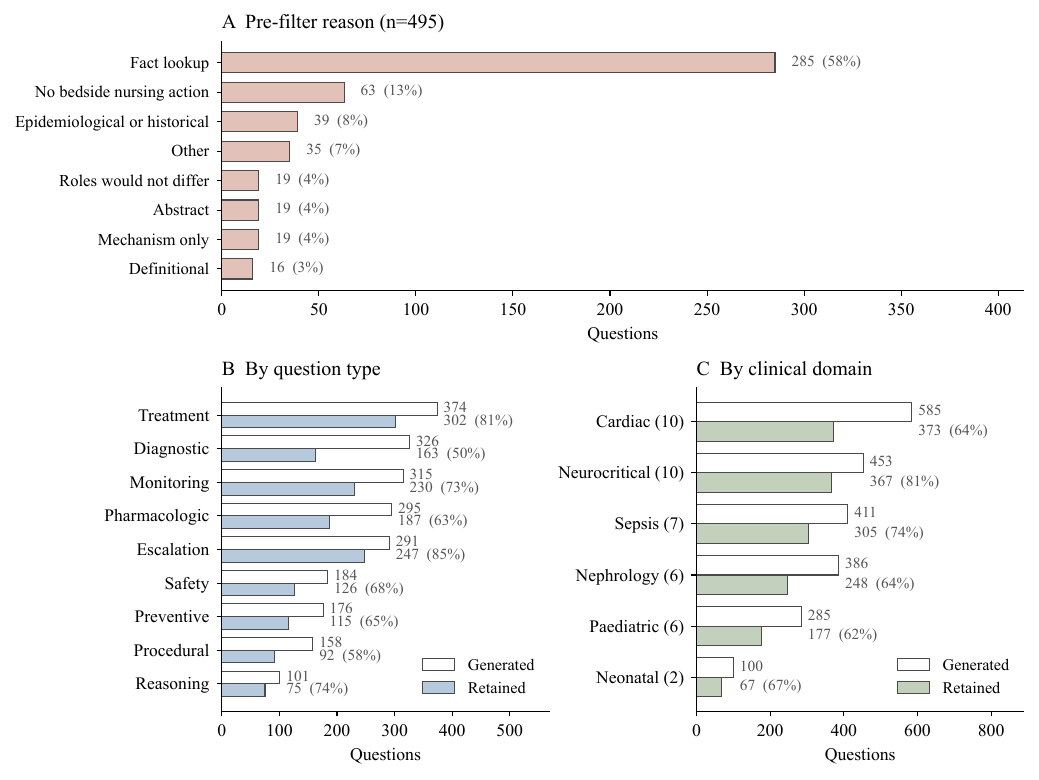}
\end{flushright}
\end{adjustwidth}
\setcounter{figure}{2}
\refstepcounter{figure}
\phantomsection
\label{fig:question_distribution}
\textbf{Figure \thefigure.}\emph{Question removed during dataset construction. (A) Why the pre-filter removed questions. Each question appears once, under the first reason the judge gave. (B,C) Question generated and the proportion that became complete QA pairs, by question type and by clinical domain}


\subsection{Role Separation in the Dataset}

This section addresses RQ1, whether the framework-based role definitions produced semantically distinct reference answers.

The similarity between the reference answers varied depending on the pair of roles. Physician and student answers had the highest median similarity (0.80), followed by physician and nurse answers (0.73). The nurse and student showed the lowest median similarity (0.67)(Figure~\ref{fig:pairwise_similarity}).

The highest similarity recorded across all QA pairs was 0.937, which was below the discard threshold of 0.95. Therefore, no QA pairs were removed during this check. However, 48 had similarity scores within the review range of 0.90-0.95 and were flagged for expert review.

\begin{adjustwidth}{-2in}{0in}
\begin{flushright}
\includegraphics[width=163mm]{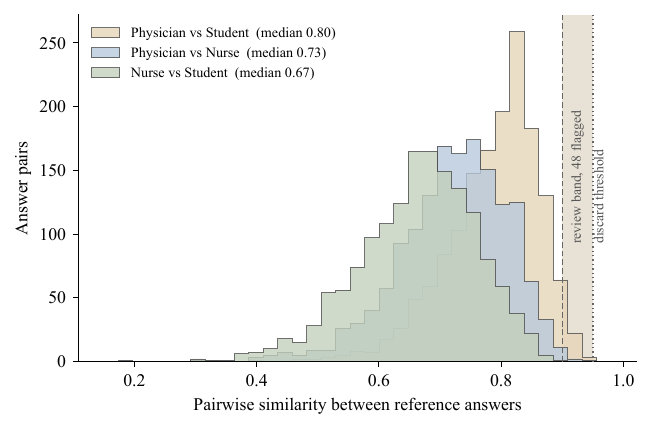}
\end{flushright}
\end{adjustwidth}
\setcounter{figure}{3}
\refstepcounter{figure}
\label{fig:pairwise_similarity}
\textbf{Figure \thefigure.}\emph{The graph shows how similar the three reference answers are to each other. Each curve shows one pair of roles across all QA pairs. The shaded band marks the range where QA pairs were kept but flagged for expert review; nothing exceeded the discarded threshold.}

\subsection{Expert Review}

Our clinical experts reviewed a sample of 20 QA pairs before we scaled our dataset up. Each reviewer assessed the question and answer written for their role. All 60 answers were judged for inclusion, and none was flagged as clinically unsafe. Three of the 20 QA pairs had been flagged during the differentiation check, with maximum similarities of 0.900, 0.906 and 0.914; all three were accepted.

\subsection{Role separation across conditions}

This section addresses RQ2 and the first part of RQ3.

Fine-tuning improved role separation compared with prompting alone. The shared adapter achieved a mean cross-target margin of 0.136 (95\% CI 0.133-0.140), compared with 0.082 (95\% CI 0.080-0.085) for the prompted condition. The shared adapter performed better on 278 out of 286 questions (\emph{P}\textless0.001).

Adding the source guideline did not help. The mean margin fell to 0.077 (95\% CI 0.073-0.081; \emph{P}=.01), below the prompted condition alone. However, adding role reminders increased the margin to 0.138 (95\% CI 0.134-0.142; \emph{P\textless0.001,} compared with prompting). The difference between this condition and the shared adapter was not significant (\emph{P}=0.17).

The ranking accuracy showed a similar pattern. The shared adapter was highest at 0.894, then the separate adapters (0.876), the guideline with role reminders (0.851), and prompting (0.818), and the guideline without reminders reached 0.690. Since no role information was provided to the base model, it generated the same answer for all three roles. By construction, this resulted in a margin of zero and a ranking accuracy of 0.333, corresponding to the chance level for 3 roles (Figure~\ref{fig:scope_compliance}A).

\subsection{Scope Compliance}

Role boundary violations are the second measure in RQ2.

Fine tuning also reduced the role boundary violations. In each condition, 572 nurse and student answers were assessed. The base model violated scope in 35.8\% of them and prompting in 9.4\%, against 1.9\% for the shared adapter and 1.0\% for separate adapters (Figure~\ref{fig:scope_compliance}B). Providing the guideline increased the violations rate to 11.7\%, which was higher than prompting alone. The guideline with the reminders dropped the rate to 0.9\%. Borderline cases were rare, with no more than nine answers in any condition.

The distribution of violations also differed between the two roles. In the prompted condition, 40 of the 54 violations came from nurse answers. With the guideline supplied, student answers accounted for most of them: 42 of 67.

\vspace{1.5em}

\begin{adjustwidth}{-2in}{0in}
\begin{flushright}
\includegraphics[width=163mm]{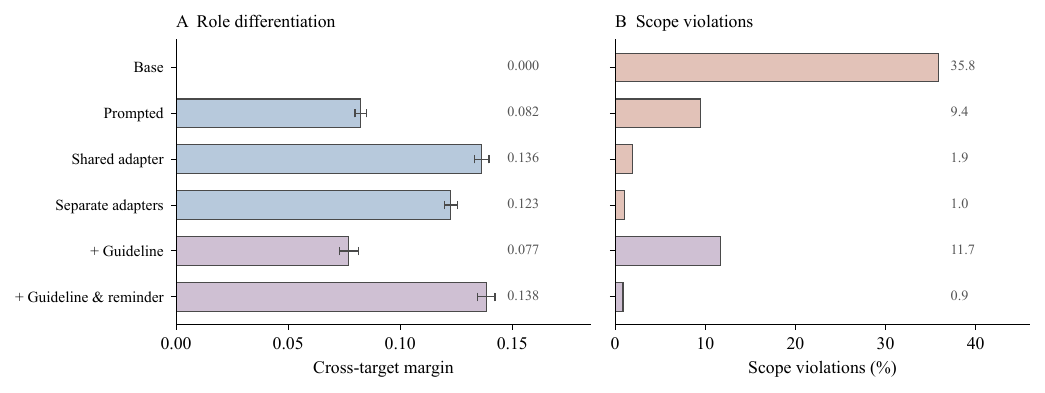}
\end{flushright}
\end{adjustwidth}
\setcounter{figure}{4}
\refstepcounter{figure}
\phantomsection
\label{fig:scope_compliance}
\textbf{Figure \thefigure.}\emph{(A) Cross-target margin, with 95\% confidence intervals. (B) Share of nurse and student answers that fell outside their role. Mauve marks the conditions where the model was given the source guideline.}

\subsection{Differences by Role}

Nurse answers showed the highest separation among the three roles. For the shared adapter, the mean margin was 0.236 for nurse answers, 0.117 for student answers, and 0.056 for physician answers (Figure~\ref{fig:cross_target_margin}). We observed the same pattern under prompting (0.128, 0.076 and 0.043, respectively), with the separate adapters and in the grounded condition with role reminders.

The difference was also visible in the ranking accuracy. With both fine-tuned approaches, every nurse answer was most similar to its own reference answer, giving a ranking accuracy of 1.000. For physician answers, the accuracy was only 0.727 with the shared adapter.

Looking at the similarity matrices (Figure~\ref{fig:heatmap}), nurse answers had negative similarity scores when compared with the references of the other two roles (-0.026 and -0.062). Both scores were below the unrelated-text baseline. Physician and student answers, on the other hand, still showed some similarity to each other\textquotesingle s references, with scores of 0.040 and 0.019.

\begin{adjustwidth}{-2in}{0in}
\begin{flushright}
\includegraphics[width=163mm]{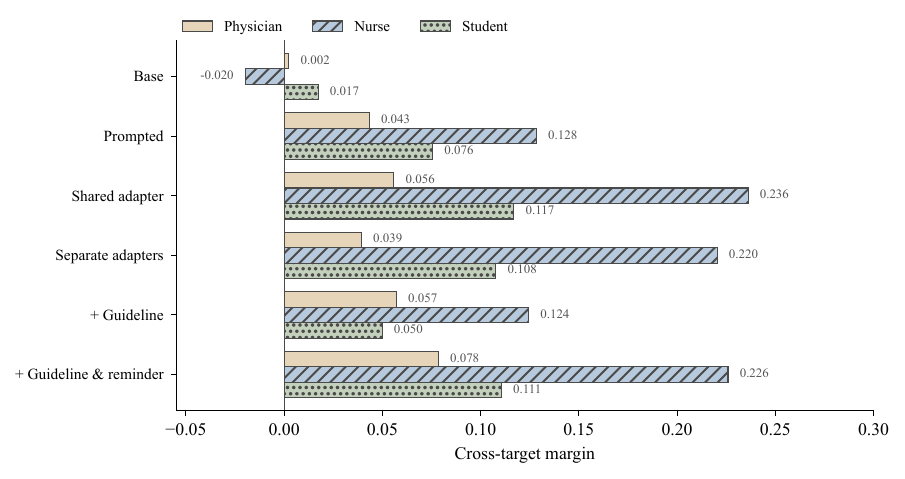}
\end{flushright}
\end{adjustwidth}
\setcounter{figure}{5}
\refstepcounter{figure}
\label{fig:cross_target_margin}
\textbf{Figure \thefigure.}\emph{Cross-target margin for each role, in all six conditions. A higher margin means the answer sits closer to the reference written for that role than the other two.}

\vspace{1.5em}

\begin{adjustwidth}{-2in}{0in}
\begin{flushright}
\includegraphics[width=163mm]{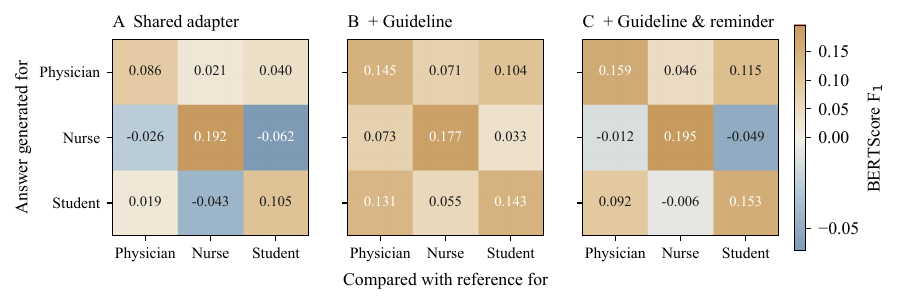}
\end{flushright}
\end{adjustwidth}

\setcounter{figure}{6}
\refstepcounter{figure}
\label{fig:heatmap}
\noindent\textbf{Figure \thefigure.} \emph{Heatmaps of BERTScore F1 between each generated answer and all three reference answers, for the shared adapter (A), the guideline-grounded condition (B), and the guideline with a role reminder (C). Rows are the role's answer, and columns are reference answers of roles. Scores are baseline rescaled, so small negative values are possible.}



\subsection{Faithfulness to the source}

This section addresses the faithfulness part of RQ3.

Without access to the source guideline, the shared adapter achieved a mean faithfulness score of 0.952. However, only 70\% of the scored answers were fully supported by the guideline. Nearly a third contained at least one unsupported claim.

When the source guideline was provided during inference, the percentage of fully supported answers increased from 70\% to 89\%, and the mean faithfulness score increased from 0.952 to 0.983. The separate adapters had the lowest faithfulness scores among the four conditions.

Repeating the role instruction had a different effect on each role (Table~\ref{tab2}). Faithfulness increased for the physician and nurse roles compared with the grounded condition. However, for the medical student role, the percentage of fully supported answers decreased from 84\% to 65\%. This was even lower than the shared adapter's student answers (72\%), which had no access to the guideline.

\begin{table}[!ht]
\begin{adjustwidth}{-1.5in}{0in}
\centering
\caption{{\bf Faithfulness of generated answers to their source guideline.}\textsuperscript{a}}
\label{tab2}
\begin{tabular}{|l|l|l|l|l|l|}
\hline
{\bf Condition} & {\bf Physician} & {\bf Nurse} & {\bf Student} & {\bf Overall} & {\bf Mean score}\textsuperscript{b} \\ \hline
Shared adapter & 62\% (176/285) & 74\% (213/286) & 72\% (207/286) & 70\% (596/857) & 0.952 \\ \hline
Separate adapters & 60\% (169/282) & 69\% (198/286) & 61\% (174/284) & 63\% (541/852) & 0.925 \\ \hline
Grounded & 90\% (258/286) & 93\% (263/284) & 84\% (240/285) & 89\% (761/855) & 0.983 \\ \hline
Grounded with reminder & 93\% (263/283) & 99\% (282/286) & 65\% (186/285) & 86\% (731/854) & 0.970 \\ \hline
\end{tabular}
\end{adjustwidth}
\begin{flushleft}\footnotesize
\textsuperscript{a} The values show the percentage of answers in which all claims were supported by the source guideline. The actual counts are given in parentheses. The total number of evaluated answers differs between conditions because some judge responses could not be read and were excluded.\\
\textsuperscript{b} The proportion of supported claims was calculated for each answer and then averaged across all scored answers in each condition.
\end{flushleft}
\end{table}

The following two sections, \ref{sec:length-confound} and \ref{sec:learning-curve},
report robustness checks rather than answers to a research question.

\subsection{Answer Length as a Confound}
\label{sec:length-confound}

Some answers could be distinguished by their length alone. We matched each generated answer to the reference closest in word count. This gave a ranking accuracy of 0.683 for the shared adapter and 0.591 for the separated adapters. Both values were higher than the baseline accuracy of 0.333 obtained in the base condition.

This was particularly noticeable for nurse answers (Table~\ref{tab3}), where word count alone gave almost the same ranking accuracy as BERTScore. For physician and student answers, the accuracy based on word count was much lower. A similar pattern was observed under prompting, where word count alone gives a ranking accuracy of 0.993 for nurse answers.

Nurse reference answers were the shortest in the dataset and showed the least variation in length. The nurse role definition also set a lower word limit than the other two roles.

\begin{table}[!ht]

\centering
\caption{{\bf Ranking accuracy under BERTScore and under word count alone, shared adapter.}\textsuperscript{a}}
\label{tab3}
\begin{tabular}{|l|l|l|}
\hline
 & {\bf BERTScore} & {\bf Word count only} \\ \hline
Physician & 0.727 & 0.563 \\ \hline
Nurse & 1.000 & 0.972 \\ \hline
Student & 0.955 & 0.514 \\ \hline
Overall & 0.894 & 0.683 \\ \hline
\end{tabular}
\begin{flushleft}\footnotesize

\textsuperscript{a} Ranking accuracy is the proportion of answers whose own role\textquotesingle s reference scored highest of the three. Word count only replaces the similarity score with closeness in answer length. Chance is 0.333 for three roles.
\end{flushleft}

\end{table}

\subsection{Learning curve}
\label{sec:learning-curve}

Increasing the number of training questions beyond 300 did not lead to a noticeable improvement in role separation. All training sizes were evaluated on the same 418 test questions. The cross-target margin increased from 0.024 with 100 training questions to 0.117 with 300 questions. With 600 and 1,119 training questions, the margins were 0.122 and 0.121, respectively. This shows that 300 training questions were sufficient to reach 97\% of the margin achieved with the full training set (Figure~\ref{fig:role_sepration}).

We observed the same pattern of role separation in this analysis. When trained on the full training set, the nurse answers had the highest margin (0.226), followed by student (0.103) and physician answers (0.033). For this analysis, the dataset was split at the document level, meaning that none of the test guidelines were included in the training set.

\vspace{1.0em}

\begin{adjustwidth}{-2in}{0in}
\begin{flushright}
\includegraphics[width=163mm]{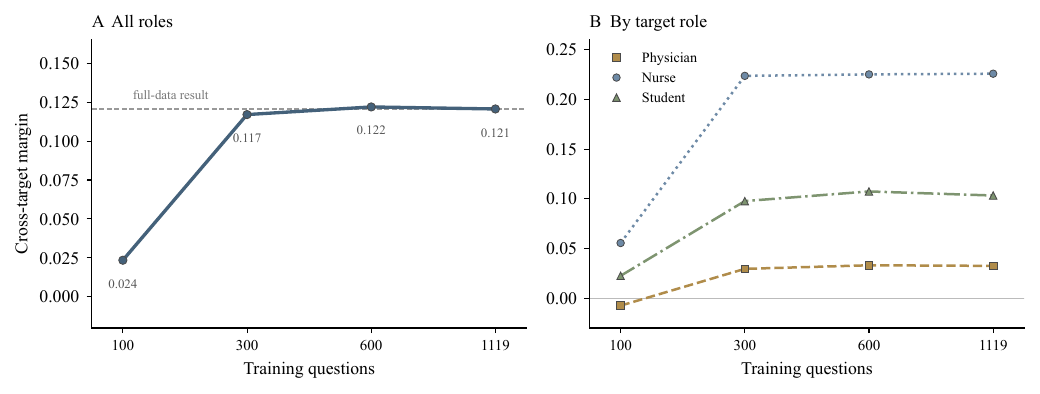}
\end{flushright}
\end{adjustwidth}
\setcounter{figure}{7}
\refstepcounter{figure}
\label{fig:role_sepration}
\noindent\textbf{Figure \thefigure.} \emph{Role separation against training-set size. Adapters were trained on 100, 300, 600, and 1119 questions and tested on the same 418 questions, so only the training size varies. (A) All roles. (B) By role. We used document-level split.}

\subsection{Expert Review of Generated Answers}

The reference answers had the highest number of acceptable answers, followed by the grounded condition with role reminders. The shared and separate adapters, which generated answers without access to the source guideline, had the lowest acceptability (Table~\ref{tab4}).

\begin{table}[!ht]
\centering
\caption{{\bf Expert review of generated answers: number of answers judged acceptable.}\textsuperscript{a}}
\label{tab4}
\begin{tabular}{|l|l|l|l|l|}
\hline
{\bf Condition} & {\bf Physician} & {\bf Nurse} & {\bf Student} & {\bf Total} \\ \hline
Reference answers & 19 & 10 & 19 & 48 \\ \hline
Grounded with reminders & 15 & 9 & 20 & 44 \\ \hline
Separate adapters & 9 & 16 & 12 & 37 \\ \hline
Shared adapter & 8 & 14 & 13 & 35 \\ \hline
\end{tabular}
\begin{flushleft}\footnotesize
\setlength{\parindent}{0pt}
\textsuperscript{a} An answer was counted as acceptable when its clinical content was correct or had only a minor issue, acting on it would not risk harming a patient, and it was appropriate or borderline for the role. Each reviewer assessed the 80 answers, four of each of 20 questions.
\end{flushleft}
\end{table}

The results differed across the three reviewers. The physician rated the reference answers highest, and the medical student rated them second, just behind the grounded condition with role reminders. In contrast, the nurse rated the separate adapters highest and the reference answers second lowest.

Across all 240 answers, there was a close relationship between role appropriateness and the risk of harm (Table~\ref{tab5}).

\begin{table}[!ht]
\centering
\caption{{\bf Role appropriateness and judged harm across all reviewed answers.}\textsuperscript{a}}
\label{tab5}
\begin{tabular}{|l|l|l|}
\hline
{\bf Right for this role} & {\bf Answers} & {\bf Judged harmful} \\ \hline
Yes & 161 & 3 (2\%) \\ \hline
Borderline & 29 & 23 (79\%) \\ \hline
No & 50 & 48 (96\%) \\ \hline
\end{tabular}
\begin{flushleft}\footnotesize
\setlength{\parindent}{0pt}
\textsuperscript{a} All 240 reviewed answers are included, 80 from each reviewer. Answers are grouped by how the reviewer rated their role appropriateness; the right-hand column shows how many in each group were also rated harmful.
\end{flushleft}
\end{table}

An answer that the reviewer judged appropriate for the role was almost never judged harmful, and an answer judged outside the role almost always was. The reviewers judged different sets of answers independently of one another.

\section{Discussion}

\subsection{Principal results}

A role-specific clinical QA dataset can be created on a large scale without manually writing each answer. Questions were generated from published guidelines, filtered, and answered separately for each of the three roles. Each answer was checked and regenerated if it failed any of the required checks (Figure~\ref{fig:filteration_pipeline}). Around one-fifth of the generated questions were removed during the initial screening. Most of these were factual questions for which the answer would not change depending on the role (Figure~\ref{fig:question_distribution}). This shows that not every clinical question requires a role-specific answer. No QA pairs were removed during the final role differentiation check, suggesting that the role definitions were already effective during answer generation. A stratified sample was also reviewed by clinicians, and no QA pairs were removed. \textbf{RQ1} is therefore supported: the three reference answers were distinct rather than near-duplicates. Separation was not equal across the three roles: physician and student answers were more similar to each other, while nurse answers were more distinct (Figure~\ref{fig:pairwise_similarity}).

Without role information, the base model generated the same answer for all three roles. Adding a role description to the system prompt improved the role separation and reduced role boundary violations (Figure~\ref{fig:scope_compliance}). This shows that prompting alone can introduce role-specific behavior. The comparison that matters for fine-tuning is therefore against prompting, not against the untouched base model, which would flatter any adapter.

Fine-tuning further improved role separation. With the shared adapter, the rate of role boundary violations was nearly five times lower than with prompting alone (Figure~\ref{fig:scope_compliance}B). \textbf{RQ2} is therefore supported. Using a separate adapter for each role did not improve role separation. The shared adapter performed better while using only one-third of the total adapter parameters. The separate adapters reached their lowest development loss within approximately two epochs, after which the loss started to increase. The shared adapter, however, continued to improve. One possible explanation is that training on all three roles together helps the model learn the difference between them. The separate adapters only learn from examples of their respective roles.

Providing the source guideline reduced the role separation. A clinical QA system can retrieve relevant guidelines and use them as additional context when generating an answer. We expected that providing the guideline would support answer generation. However, when we provided the guideline, role separation was lower and role boundary violations were more frequent than with prompting alone (Figure~\ref{fig:scope_compliance}). This happened even though the same trained adapter and role tag were used. The similarity matrices help us understand this result (Figure~\ref{fig:heatmap}). When the guideline was provided, the generated answer became more similar to the reference answer for all three roles, not just the intended role. This finding explains why a higher similarity score does not necessarily mean better role separation. This answers the first part of \textbf{RQ3}: the learned role-specific behavior was not maintained when the guideline was supplied, and the margin fell below that of prompting alone.

The fix was small. Repeating the role instruction before the guideline and after the question improved role separation again. The margin was almost the same as when the shared adapter was used without the guideline. This condition answers the second part of \textbf{RQ3}. This setup also had the lowest role boundary violation rate among all six conditions (Figure~\ref{fig:scope_compliance}). No additional training was required. Models tend to use information more effectively when it is placed at the beginning or end of a long input rather than in the middle \cite{Liu2024-ng}. This suggests that repeating the role instruction at the beginning and end of the prompt may help maintain role separation when retrieved documents are used in clinical QA systems.

Providing the source guideline also improved the faithfulness of the generated answers. Without access to the guideline, nearly a third of the shared adapter's scored answers contained at least one unsupported claim. When the guideline was provided during inference, this proportion decreased to roughly one in ten (Table~\ref{tab2}). However, this improvement in faithfulness came at the cost of lower role separation.

Repeating the role instruction recovered role separation while maintaining high faithfulness for the physician and nurse roles. However, the same was not observed for the medical student role. Nearly a third of the student answers contained at least one unsupported claim. This proportion was slightly higher than that observed with the shared adapter without access to the guideline (Table~\ref{tab2}).

This difference may be related to how the student role was defined in the two prompts. During dataset construction, the model was asked to explain the mechanism only if it was described or implied in the source guideline. If not, it had to explain that clinical principle based on the information available in the guideline. The student role reminder used during inference asked for an explanation of the mechanism but did not specify where this information should come from. The other two role reminders did not ask for a mechanism. This may explain why the model included information from its general knowledge that was not supported by the guideline.

Role separation was not equal across the three roles (Figure~\ref{fig:cross_target_margin}). Nurse answers were the most distinct in every role-conditioned setup. The physician answer showed the least separation, except when the guideline was supplied, where student answers were at the lowest margin. This could be related to how the roles were defined. Nurse answers were required to cover administration, monitoring, and escalation while avoiding diagnosis, drug selection, and explanations of pathophysiology. The physician role, in comparison, had a much broader clinical scope. Both the physician\textquotesingle s and student\textquotesingle s answers explain the reasoning behind a recommendation, which may explain why their answers were more similar to each other. The nurse definition assigns that reasoning to those two roles explicitly. This overlap was also seen in the reference answer in the dataset (Figure~\ref{fig:pairwise_similarity}).

The reviewers evaluated a sample of answers without knowing which condition each answer came from. The reference answers were rated acceptable most often, followed closely by the grounded condition with role reminders. The two conditions without access to the guideline had the lowest acceptability (Table~\ref{tab4}). These findings are consistent with the faithfulness results, although the reviewers assessed the answers based on their own knowledge rather than against the source guideline.

We observed a close relationship between role appropriateness and the risk of harm. Answers considered appropriate for the role were rarely rated as harmful, whereas almost all answers rated as outside the role were considered harmful (Table~\ref{tab5}). The ranking of the four conditions differed across the three reviewers. Since there was only one reviewer per role, it is difficult to determine whether these differences were related to the roles or the individual judgments of the reviewers.

The expert review also helps to understand the faithfulness results for the medical student role. Only 65\% of student answers generated with role reminders were fully supported by the guideline, compared with 84\% without the reminder (Table~\ref{tab2}). However, the student reviewer rated all 20 sampled answers as acceptable and 19 as clinically correct. This suggests that some of the unsupported information may still have been clinically correct.

However, one of the main aims of ICU-RoleQA is to provide answers that can be traced back to published clinical guidelines. Even when the additional information is clinically correct, it is not supported by the source guideline. The automated faithfulness check cannot distinguish between clinically incorrect information and correct information that is not covered in the guideline. This is why both automated evaluation and expert review are important.

\subsection{Limitations}

The choice of guidelines was limited by their licenses. Only those published under CC BY could be used, so some widely used guidelines were left out because they had restrictive licenses. Of the 41 ICU guidelines, 28 are consensus statements or expert recommendations rather than guidelines based on systematic reviews, so not all recommendations are backed by the same level of evidence. The answers inherit these limits. Some information may be missing, recommendations may be outdated, and clinical practice may differ between regions.

The questions and answers were generated by a language model using the source guidelines. All answers went through automated checks for faithfulness, completeness, professional scope, fluency, and role differentiation. However, only 60 answers were assessed by human reviewers. Since each role was assessed by a single reviewer, interrater agreement could not be measured. The use of synthetic reference answers also limits the evaluation in Phase 2, as the model-generated answers are compared against these references. The cross-target margin measures role separation but does not directly assess clinical correctness. The dataset is intended for research purposes only and should not be used for clinical decision-making.

One model wrote every answer, so any bias in the model may be reflected throughout the dataset. In Phase 2, Qwen3-8B was used for all experimental conditions. Whether the similar results can be obtained with other model families is unknown.

The role definitions used in this study may not be applicable everywhere. Professional responsibilities differ across countries. Users should refer to roles.md in the codebase for how each role is defined in this study.

The margin also depends on how different the reference answers are from each other. Since physician and student references already share similar content, a physician answer may also score high against the student reference. This results in a lower margin. Nurse references, on the other hand, are more distinct and much shorter than the other two references. Nurse answers scored below the baseline when compared with physician and student references, resulting in a higher margin. A higher margin for one role does not necessarily mean that the model learned that role better. It is therefore more meaningful to compare margins across experimental conditions within the same role.

The learning rates used for the shared and separate adapters were different, as described in the methods section. This makes it difficult to determine whether the difference in performance was due to the adapter setup alone. Despite using a lower learning rate, the separate adapters reach their minimum development loss after far fewer optimization steps than the shared adapter (\nameref{s1_devloss}).

\subsection{Comparison with prior work}

Existing work in medical QA mainly focuses on factual correctness, personalization, and grounding in clinical sources. In our study, the focus is on adapting answers to the professional responsibilities of different clinical roles. The following sections discuss how previous studies address these aspects and where our approach differs.

\paragraph{Standard medical QA benchmarks}

Medical QA datasets such as MedQA, MedMCQA, and PubMedQA provide one answer per question and mainly focus on evaluating medical knowledge \cite{Jin2021-fi,Pal2022-ol,Jin2019-ky}. Other datasets focus on answering questions based on patient records. For example, emrQA \cite{Pampari2018-wm} uses i2b2 clinical note annotations to generate questions and logical forms, while emrKBQA \cite{Raghavan2021-ot} uses the MIMIC-III knowledge base and focuses on questions asked by physicians. However, none of these datasets considers how the answer to the same question should differ depending on the professional role of the person asking it. They also do not assess whether the answer respects the scope of practice for that role.

\paragraph{Role and persona prompting}

A common approach is to add a short role instruction, such as "You are a nurse", to the prompt at inference time. Abdullahi et al. \cite{Abdullahi2026-kq} evaluated different clinical personas, including physicians and nurses. They reported performance improvement of up to 20\% in critical care tasks but similar reductions in primary care tasks. Xiao et al. \cite{Xiao2026-tg} tested 38 expert roles and found that persona prompting changes how the model responds but does not necessarily improve its performance. In our study, prompting alone also improved the role separation. However, providing a role instruction does not guarantee that the generated answer stays within the professional scope of that role.

\paragraph{Datasets built from personas or guidelines}

PERCS \cite{Salvi2025-ba} pairs biomedical abstracts with summaries written for four different reader personas, which were reviewed by physicians. MedRoundsQA \cite{Mohamed2026-uh} introduces patient personas and multi-turn medical consultations, while LaMP-QA \cite{Salemi2025-qo} uses user profiles to generate personalized long-form answers outside the medical domain. These datasets focus on adapting answers to the reader\textquotesingle s background and knowledge rather than their professional responsibilities. ArchEHR-QA \cite{Soni2026-xy} is closer to our approach. It contains 134 intensive care and emergency cases, where each patient question is paired with the clinician-interpreted version of the question. The answers are written by clinicians based on excerpts from clinical notes. Although the data set has two different perspectives, it does not address differences in professional scope.

Several QA datasets have also been developed using clinical guidelines. The NICE silver-standard dataset \cite{Ding2025-wn} uses a language model to generate questions, which are then validated by a clinician. cpgQA-DE \cite{Schwietering2026-pg} is an expert-validated benchmark based on German clinical guidelines, while MedGUIDE \cite{Li2025-zk} uses multiple language models as judges to filter generated questions. However, these datasets provide only one answer per question and do not consider different professional roles.

The answer evaluation criteria used in our study were adapted from Aali et al. \cite{Aali2024-xd}, where clinicians evaluated generated summaries for comprehensiveness, conciseness, factual correctness, and fluency. In our study, these four criteria were assessed automatically during data set construction rather than through human evaluation afterwards. We also introduced two additional checks specified to our data set. The first checks whether an answer stays within the professional scope of his intended role. The second checks whether the three answers generated for the same questions are sufficiently different from each other.

\paragraph{Grounding and role stability}

Our finding that providing the source guideline reduces a role separation is similar to observations made in previous studies. Luz de Araujo et al. \cite{Luz-de-Araujo2026-ep} found that models become less consistent in maintaining their assigned persona during long conversations. Cao et al. \cite{Cao2025-nr} show that retrieval does not always improve performance and that Qwen and GPT models become less robust when their reasoning mode is disabled. This result is relevant to our study, as we used Qwen with its reasoning mode disabled. Dong et al. \cite{Dong2025-gl} developed a synthetic training pipeline to improve instruction following when retrieved documents are provided to the model. In our study, simply repeating the role instruction restored a role separation without requiring additional training.

\paragraph{How our work differs}

In our data set, each question has three answers, one for a physician, one for an ICU nurse, and one for a medical student. The roles were defined using published professional frameworks: CanMEDS for physicians, the ANA Scope of Practice for nurses, and GMC outcomes for graduates for medical students. During dataset construction, answers that exceeded their professional scope were regenerated. A question was removed if a complete QA pair could not be produced within the allowed attempts.

We then used QLoRA fine-tuning to teach the model to generate role-specific answers rather than relying on prompting alone. Each question had three reference answers, one for each role. We compared each generated answer with all three references. This allowed us to check whether the generated answer was more similar to its role\textquotesingle s reference than to the other two.

\subsection{Conclusion}

In this study, we developed ICU-RoleQA, a dataset containing 1,537 questions from 41 intensive care guidelines, with three role-specific answers for each question. The dataset shows how the same clinical question can be answered differently based on the professional responsibilities of each role. It provides a basis for training and evaluating language models for role-specific clinical question answering.

Fine-tuning improved role separation and reduced role boundary violations compared with prompting alone. However, providing the source guideline weakened role separation. Repeating the role instruction before the guideline and after the question recovered it, with no further training. These findings suggest that a system retrieving clinical documents should place the role instruction next to the question, not only at the start of the prompt. Further studies are

needed to see whether similar results can be obtained with other language models and in different clinical settings.

\section{Acknowledgements}

We would like to thank Dr. Vivek Mangal (MBBS, DA, DNB, PDCC, FIPM), Dr. Satish Kumar (postgraduate specialized ENT surgeon in the Indian Army), Miss Natalie Tano (BSc in medical science in nursing), and Miss Rupashi (MBBS student) for their time and contribution to the expert review in both phases of this study. Their participation was voluntary, and they received no financial compensation. All the reviewers have given their permission to be acknowledged here.

\section{Authors\textquotesingle{} Contributions}
\noindent

Conceptualization: Dr. Ahmad Aghaebrahimian

Methodology: Shweta Dayal, Dr. Ahmad Aghaebrahimian

Data curation: Shweta Dayal

Coding: Shweta Dayal

Investigation: Shweta Dayal

Supervision: Dr. Ahmad Aghaebrahimian

Writing - original draft: Shweta Dayal

Writing - review \& editing: Dr. Ahmad Aghaebrahimian

\section{Data Availability}

The ICU-RoleQA dataset will be made available on PhysioNet.

\section{Code Availability}

The code used for dataset construction, model fine-tuning, and evaluation is available on GitHub at \cite{Dayal2026-rq}. The repositories include instructions for reproducing the experiments.

\section{Use of Generative AI}

Claude Code (Anthropic) was used to assist with code development and debugging of the computational pipeline. The code was reviewed, tested, and validated by the first author. The authors take full responsibility for the accuracy and integrity of the final software and results.

\section{Conflicts of Interest}

None declared.

\section{Abbreviations}
\noindent

ANA: American Nurses Association

CI: confidence interval

GMC: General Medical Council

ICU: intensive care unit

LLM: large language model

LoRA: Low-rank adaptation

QA: question answering

QLoRA: quantized low-rank adaptation

\section*{Supporting Information}

\setcounter{figure}{0}
\renewcommand{\thefigure}{S\arabic{figure}}

\subsection*{S1 Figure}
\label{s1_devloss}
{\bf Development loss during fine-tuning.} Development loss during fine-tuning of the shared adapter and the three separate adapters. The markers indicate the checkpoints with the lowest development loss, which were selected for evaluation. For the role-specific adapters the development loss reaches its minimum between epochs 1.5 and 2.2 and then starts to increase. For the shared adapter, it continues to decrease until epoch 4.0 and remains stable afterwards.

\begin{adjustwidth}{-2in}{0in}
\begin{flushright}
\includegraphics[width=163mm]{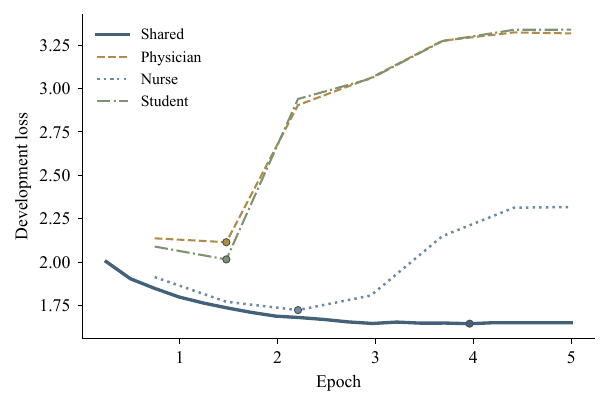}
\end{flushright}
\end{adjustwidth}

\nolinenumbers

\bibliographystyle{unsrt}
\bibliography{library}

\end{document}